\ifdefined\pdfminorversion\pdfminorversion=7\relax\fi
\documentclass{article}
\ifdefined\XeTeXversion\AtBeginDocument{}\fi

\usepackage[T1]{fontenc}
\usepackage{microtype}
\usepackage{graphicx}
\usepackage{booktabs}
\usepackage{xcolor}
\usepackage{amsmath,amssymb}
\usepackage{balance}
\usepackage[hyperfootnotes=false]{hyperref}
\usepackage[preprint]{icml2026}
\newcommand{\paperauthor}[2]{%
  \mbox{\textbf{#1}\,\textsuperscript{#2}}\addtofullauthorlist{#1}%
}
\newcommand{\paperauthors}{%
\begin{icmlauthorlist}
  \paperauthor{Lai Wei}{1,2}\quad
  \paperauthor{Xiangyu Zou}{4}\quad
  \paperauthor{Linghe Kong}{1}\quad
  \paperauthor{Weiran Huang}{\textdagger\,1,3}%
\end{icmlauthorlist}
}
\newcommand{\paperaffiliations}{%
  \textsuperscript{1}School of Computer Science, Shanghai Jiao Tong University
  \textsuperscript{2}Zhongguancun Academy
  \textsuperscript{3}Shanghai Innovation Institute
  \textsuperscript{4}Shenzhen University.
  First author: Lai~Wei~\mbox{\textless{}\href{mailto:waltonfuture@sjtu.edu.cn}{waltonfuture@sjtu.edu.cn}\textgreater{}}%
}
\newcommand{\papercontacts}{%
  \icmlcorrespondingauthor{Weiran~Huang\nobreak}{\mbox{\href{mailto:weiran.huang@sjtu.edu.cn}{weiran.huang@sjtu.edu.cn}}}%
}

\newcommand{\MainRows}{%
Qwen3.8-27B & Original & 29.20 / 39.34 & 5.38 / 8.60 & 17.79 / 25.64 & 9.29 / 16.22 & 15.41 / 22.45 \\
 & \textbf{Fine-tuned} & \textbf{53.89 / 70.49} & \textbf{15.05 / 22.04} & \textbf{34.78 / 42.31} & \textbf{34.29 / 50.68} & \textbf{34.50 / 46.38} \\
\midrule
Muse-Glimmer-30B & Original & 9.63 / 19.26 & 1.75 / 4.30 & 16.35 / 22.12 & 8.45 / 17.57 & 9.04 / 15.81 \\
 & \textbf{Fine-tuned} & \textbf{42.93 / 61.48} & \textbf{12.50 / 20.43} & \textbf{29.73 / 37.82} & \textbf{32.77 / 47.30} & \textbf{29.48 / 41.76} \\
\midrule
Gemma-4-26B-A4B-it & Original & 14.65 / 20.49 & 0.81 / 1.61 & 8.17 / 13.78 & 1.01 / 2.70 & 6.16 / 9.65 \\
 & \textbf{Fine-tuned} & \textbf{30.84 / 43.85} & \textbf{6.32 / 12.37} & \textbf{20.91 / 30.45} & \textbf{16.72 / 27.70} & \textbf{18.70 / 28.59} \\%
}

\newcommand{\ModelComparisonRows}{%
HY4 Flash (high) & 60.35 / 72.95 & 24.46 / 32.80 & 37.50 / 44.87 & 50.00 / 68.24 & 43.08 / 54.72 \\
DeepSeek V4.1 Flash (max) & 51.95 / 65.98 & 19.89 / 29.03 & 36.14 / 43.91 & 43.07 / 60.14 & 37.76 / 49.77 \\
MiniMax M3.1 Flash (high) & 43.95 / 61.89 & 5.91 / 11.83 & 23.56 / 35.26 & 12.67 / 26.35 & 21.52 / 33.83 \\
\midrule
Goedel-Prover-V2-32B & 46.62 / 56.15 & 7.12 / 10.75 & 27.80 / 38.14 & 16.55 / 30.41 & 24.53 / 33.86 \\
OProver-32B & 23.57 / 38.52 & 5.38 / 10.75 & 10.66 / 22.44 & 9.29 / 18.92 & 12.22 / 22.66 \\
\midrule
Qwen3.8-27B + Riemann-8K & 53.89 / 70.49 & 15.05 / 22.04 & 34.78 / 42.31 & 34.29 / 50.68 & 34.50 / 46.38 \\%
}

\newcommand{\SourceRows}{%
Nemotron & 1,000 & 45.80 / 63.11 & 8.60 / 13.44 & 27.20 / 38.28 \\
Riemann-8K & 1,000 & 38.22 / 52.46 & 6.72 / 12.37 & 22.47 / 32.41 \\
\midrule
Joint & 2,000 & \textbf{49.49 / 67.21} & \textbf{11.29 / 18.28} & \textbf{30.39 / 42.75} \\%
}

\newcommand{\CorpusComparisonRows}{%
Agentic-Prover (35,112) & 45.18 / 60.66 & 7.53 / 11.83 & 26.20 / 33.65 & 18.07 / 28.38 & 24.25 / 33.63 \\
Nemotron (100,000) & 35.45 / 57.38 & 5.24 / 10.75 & 25.00 / 34.62 & 15.71 / 27.70 & 20.35 / 32.61 \\
\midrule
Riemann-8K (8,058) & \textbf{53.89 / 70.49} & \textbf{15.05 / 22.04} & \textbf{34.78 / 42.31} & \textbf{34.29 / 50.68} & \textbf{34.50 / 46.38} \\%
}

\newcommand{\TrainingRows}{%
Whole proof & 3,976 & 3,976 & 6,176 & 74.60\% \\
Process & 574 & 806 & 1,882 & 25.40\% \\
\midrule Total & 4,139 & 4,782 & 8,058 & 100.00\% \\%
}

\newcommand{\SuccessCostRows}{%
miniF2F & Base & 29.20 & 39.34 & 23,722 & 57.5 & 84,247 \\
 & SFT & 53.89 & 70.49 & 14,732 & 16.9 & 42,226 \\
ProofNet & Base & 5.38 & 8.60 & 29,515 & 77.6 & 115,326 \\
 & SFT & 15.05 & 22.04 & 19,561 & 25.0 & 72,703 \\%
}

\newcommand{\FormatRows}{%
Whole proof & 10,637 & 3,976 & 6,176 & 119,923,681 & 74.60\% \\
Process & 1,028 & 806 & 1,882 & 40,841,034 & 25.40\% \\
\quad Continuation & 330 & 263 & 630 & 9,808,432 & 6.10\% \\
\quad Bridge & 37 & 21 & 44 & 1,632,086 & 1.02\% \\
\quad Hinted proof & 648 & 514 & 1,186 & 29,170,424 & 18.14\% \\
\quad Repair & 13 & 8 & 22 & 230,092 & 0.14\% \\
\midrule Total & 11,665 & 4,782 & 8,058 & 160,764,715 & 100.00\% \\%
}

\newcommand{\TeacherRows}{%
DeepSeek V4.1 Flash & 3,659 & 44.06\% & 3,584 & 1,108 & 3,126 & 954 \\
HY4 Flash & 3,194 & 25.36\% & 3,153 & 797 & 2,780 & 692 \\
HY4 Standard & 621 & 17.00\% & 621 & 277 & 607 & 247 \\
MiMo V2.6 Pro & 584 & 13.58\% & 584 & 61 & 488 & 27 \\
\midrule Both Flash models & 6,853 & 69.42\% & 4,436 & 3,744 & 3,857 & 3,241 \\
HY4 Standard + MiMo V2.6 Pro & 1,205 & 30.58\% & 1,038 & 346 & 898 & 282 \\%
}

\newcommand{\ProverBenchRows}{%
Calculus & 90 & 16.11 & 29.44 & 13.33 & 21.11 & 33.33 & 12.22 \\
Linear algebra & 44 & 35.23 & 53.98 & 18.75 & 45.45 & 65.91 & 20.45 \\
Number theory & 39 & 12.18 & 20.51 & 8.33 & 15.38 & 25.64 & 10.26 \\
Abstract algebra & 38 & 2.63 & 15.13 & 12.50 & 7.89 & 21.05 & 13.16 \\
Elementary algebra & 30 & 24.17 & 60.83 & 36.67 & 40.00 & 66.67 & 26.67 \\
Real analysis & 29 & 25.86 & 47.41 & 21.55 & 41.38 & 62.07 & 20.69 \\
AIME & 15 & 0.00 & 10.00 & 10.00 & 0.00 & 26.67 & 26.67 \\
Functional analysis & 10 & 22.50 & 45.00 & 22.50 & 30.00 & 50.00 & 20.00 \\
Probability & 10 & 20.00 & 25.00 & 5.00 & 30.00 & 30.00 & 0.00 \\
Complex analysis & 7 & 10.71 & 57.14 & 46.43 & 28.57 & 71.43 & 42.86 \\
\midrule All problems & 312 & 17.79 & 34.78 & 16.99 & 25.64 & 42.31 & 16.67 \\%
}

\newcommand{\ScalingRows}{%
Original & 29.20 / 39.34 & 5.38 / 8.60 & 17.79 / 25.64 & 9.29 / 16.22 & 15.41 / 22.45 \\
\midrule
2,000 & 36.99 / 52.46 & 6.99 / 12.90 & 22.76 / 32.05 & 18.07 / 29.73 & 21.20 / 31.79 \\
4,000 & 48.26 / 66.39 & 10.89 / 17.20 & 31.73 / 39.42 & 26.18 / 41.89 & 29.26 / 41.23 \\
6,000 & 52.77 / 70.49 & 15.05 / 24.19 & 32.53 / 41.99 & 32.26 / 45.95 & 33.15 / 45.65 \\
8,058 & 53.89 / 70.49 & 15.05 / 22.04 & 34.78 / 42.31 & 34.29 / 50.68 & 34.50 / 46.38 \\%
}

\makeatletter
\newcommand{\printpaperaffiliations}{%
  \global\icml@noticeprintedtrue
  \begingroup
    \let\thefootnote\relax
    \hypersetup{urlcolor=black}
    \footnotetext{\raggedright\hspace*{-\footnotesep}\paperaffiliations.
      \textsuperscript{\textdagger}Correspondence to: \icmlcorrespondingauthor@text.}%
  \endgroup
}
\makeatother
\newcommand{\pa}[1]{\ensuremath{\mathrm{pass@}#1}}
\newcommand{\norm}[1]{\lVert #1\rVert}
\icmltitlerunning{Riemann-8K}
\hypersetup{pdftitle={Riemann-8K: Mining a Riemann Hypothesis Formalization for High-Quality Verified Training Data},
  pdfsubject={Formal mathematics and supervised training data}}
\begin{document}

\twocolumn[
\icmltitle{Riemann-8K: Mining a Riemann Hypothesis Formalization \mbox{for High-Quality Verified Training Data}}
\paperauthors
\papercontacts
\icmlkeywords{formal theorem proving, supervised fine-tuning, Lean, data curation}
\vskip 0.3in
]
\printpaperaffiliations
\clubpenalty=10000
\widowpenalty=10000
\hyphenpenalty=300
\finalhyphendemerits=1000000
\brokenpenalty=10000

\begin{abstract}
In November 2026, Levent Alp\"oge released a proof of the Riemann hypothesis developed with Claude, ending a 167-year search. The accompanying library spans more than 17 million lines of Lean. Replaying a proof in this library up to a chosen step recovers both the goal and the facts available to prove it. We use this context to turn intermediate theorems and unfinished proofs into training problems. Four teacher models propose solutions, which we verify in Lean against the original statement. The resulting dataset, \textbf{\mbox{Riemann-8K}}, pairs reasoning with verified formal answers in 8,058 demonstrations drawn from 4,139 theorems. We fine-tune three open-weight models and evaluate them on four public benchmarks. In all twelve comparisons, one attempt after training succeeds more often than four attempts before training. For each model, theorems missed in all four original attempts contribute over three quarters of the gain in mean \pa{1}. For Qwen3.8-27B, \pa{4} rises from 39.34\% to 70.49\% on miniF2F and from 8.60\% to 22.04\% on ProofNet. Our project page is at \href{https://github.com/waltonfuture/Riemann-8K}{\mbox{\small\texttt{github.com/waltonfuture/Riemann-8K}}}.
\end{abstract}

\section{Introduction}

The Riemann hypothesis fits in a single sentence. In 1859, while studying the distribution of prime numbers, Bernhard Riemann conjectured that every nontrivial zero of the zeta function has real part \(1/2\) \citep{clayrh}. On November 20, 2026, Levent Alp\"oge released a formal proof developed with Claude \citep{alpoege2026}. The following day, the Lean FRO and the Mathlib Initiative certified that the proof establishes the conjecture as stated in mathlib \citep{leanmathlib2026}. The mathematics assembled to prove that single sentence fills more than 17 million lines of Lean.

Those files record thousands of mathematical decisions that a prover could learn to make. One common way to train provers is to translate competition problems into Lean and generate proofs for the resulting statements \citep{ying2024workbook,xin2024synthetic}. Another is to extract the tactics applied at individual proof states in a formal library \citep{yang2023leandojo}. Some of the most consequential decisions in a research proof lie between these two levels. A mathematician may need to choose an intermediate claim, prove it, and put it to use several steps later. Turning that choice into an exercise requires recovering the facts available at the time and checking whether the proposed claim supports the rest of the proof.

One such choice arises in a theorem about infinite products. For nonzero real factors \(a_v\) with \(\sum_v |a_v-1|<\infty\), the product cannot vanish. The original proof rewrites each factor as \(1+(a_v-1)\) to apply a known result. We stopped just before that step and asked a teacher model to propose a lemma, prove it, and finish the argument.

The teacher chose to study the \emph{reciprocals}. It proved that they satisfy the same summability condition as the original factors. Both products then converge and multiply to one, so neither can vanish. Lean accepts this argument even though its key lemma is absent from the source proof.

\begin{figure*}[t]
\centering\includegraphics[width=\textwidth]{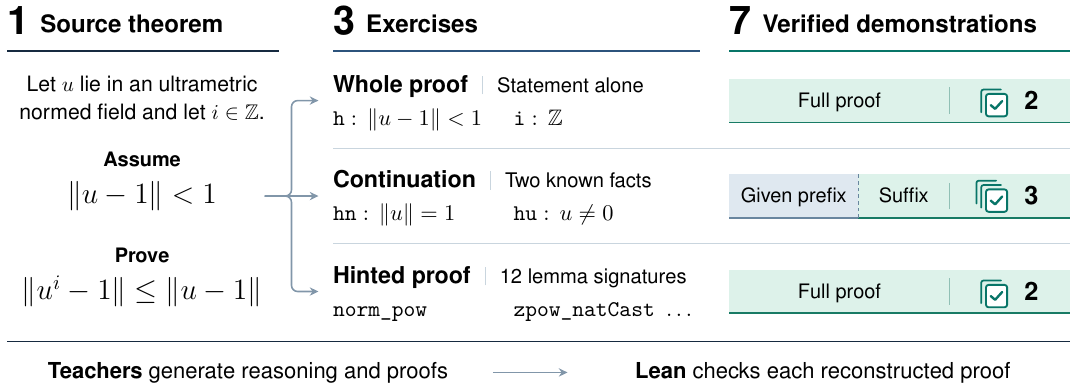}
\captionsetup{skip=5pt}
\caption{One theorem yields three exercises and seven verified demonstrations. Given the statement alone or with lemma hints, the teacher writes a full proof (green). For a continuation, the teacher adds a suffix (green) to the supplied prefix (blue). The counts on the right show how many solutions Lean accepts for each exercise.}
\label{fig:construction}
\end{figure*}

Leaving the choice of lemma open allowed the teacher to find a different proof. We can apply the same idea at other points in the argument by varying what we give the solver while keeping the theorem fixed. Figure~\ref{fig:construction} illustrates this approach with a bound on integer powers in an ultrametric normed field. A solver can prove the bound from the statement alone, continue from two established facts, or work from the signatures of twelve suggested lemmas. The three exercises yield seven verified demonstrations.

The resulting dataset, \textbf{Riemann-8K}, contains 8,058 demonstrations for 4,782 exercises drawn from 4,139 parent theorems across 70 mathematical families. Tracing the dependencies of the final proof of the Riemann hypothesis through the compiled Lean library leads to 3,073 of these parent theorems.

To study how well this training transfers beyond the source library, we fine-tune \mbox{Qwen3.8-27B}, \mbox{Muse-Glimmer-30B}, and \mbox{Gemma-4-26B-A4B-it} on Riemann-8K. Our evaluation covers four public benchmarks ranging from olympiad problems to undergraduate mathematics. In all twelve comparisons, \pa{1} after training exceeds \pa{4} before training. Qwen's mean \pa{4} more than doubles, from 22.45\% to 46.38\%. Its mean \pa{1} and \pa{4} improve at every increase in training set size from 2,000 to 8,058 demonstrations. With 4,000 examples, Qwen already exceeds its original four-attempt coverage in a single attempt on every benchmark.

A model can improve its \pa{1} by solving new problems or by succeeding more often on problems it already solves. We track each theorem across checkpoints to separate these effects. For all three models, more than three quarters of the gain in mean \pa{1} comes from theorems the original model missed in all four attempts.

\section{The Riemann-8K Dataset}
\label{sec:construction}

A \emph{parent theorem} is a declaration in the source library. An \emph{exercise} specifies the context a learner receives and the part of the proof it must supply. A \emph{demonstration} pairs the exercise with a teacher's reasoning and a verified formal answer. In Figure~\ref{fig:construction}, for example, the three solutions to the same continuation count as three demonstrations of one exercise.

We replay each reference proof in its original Lean environment to establish that the exercise can be solved from the supplied context. A teacher sees this context and the goal, but the reference solution stays hidden. We reconstruct the complete proof from the teacher's answer and check it against the parent theorem.

\subsection{Recovering the Context of a Theorem}

A theorem can rely on local notation, instances, and earlier lemmas. In the infinite-product example, a preceding lemma in the file establishes convergence, which the teacher uses in its argument with reciprocals. Later declarations may reveal a solution. We use Lean's parser to retain the file through the theorem header and withhold the proof and everything that follows.

We check the boundary by reinserting the proof and trailing syntax and requiring exact reconstruction through the end of the declaration. We save the theorem's \emph{closed type}, the proposition Lean obtains by binding the local parameters. This fixes the meaning of the target even when it depends on variables introduced earlier in the file.

Among 175,187 Lean files, 5,905 have no imports from the project. Replaying them with their external imports yields 14,425 whole-proof candidates from 4,681 modules. We group candidates by module, keep each closed type in one split, and check training prefixes for held-out types. The training split contains 10,637 parent theorems.

To trace the training set back to the final proof, we start from the declaration \texttt{riemannHypothesis} in the Riemann Proof Map \citep{lzicar2026map} and follow references in the types and bodies of compiled declarations. Matching by module and fully qualified name places 74.24\% of the retained parent theorems in the graph. They contribute 5,894 demonstrations.

The median shortest path to a matched theorem spans 20 references. The 14-step path to the infinite-product theorem passes through an argument about Euler products. Reaching the integer-power bound in Figure~\ref{fig:construction} takes 30 steps through results on eigenvalues.

\subsection{Proofs as Problem Sets}

The \emph{whole-proof} exercise in Figure~\ref{fig:construction} concerns an element \(u\) of an ultrametric normed field with \(\norm{u-1}<1\). It asks for a proof that every integer \(i\) satisfies
\begin{equation}
  \norm{u^i-1}\leq\norm{u-1}.
  \label{eq:running}
\end{equation}
An earlier lemma gives the bound for natural exponents. To extend it to negative powers, the source proof establishes \(\norm{u}=1\) and \(u\ne0\). A \emph{continuation} supplies the proof through those two facts. The solver can then use the identity \(u^{-n}-1=-(u^n)^{-1}(u^n-1)\). Since the multiplier has norm one, the bound for \(n\) transfers to \(-n\).

A \emph{hinted proof} provides the signatures of candidate lemmas. Here the list contains twelve declarations, including \texttt{norm\_pow} and \texttt{zpow\_natCast}. The solver must decide which lemmas are useful and construct the entire proof. In particular, the prompt leaves the derivation of \(\norm{u}=1\) to the solver.

A \emph{bridge} exercise leaves the choice of an intermediate statement open. In the example from the introduction, the supplied prefix ends after expressing the summability hypothesis in norm notation. The prompt contains the goal \(\prod_v a_v\ne0\) and the hypotheses, with no mention of reciprocals. HY4 Flash proposes the lemma \(\sum_v |a_v^{-1}-1|<\infty\). To prove it, the teacher observes that \(|a_v-1|<1/2\) outside a finite set. There \(|a_v|>1/2\), so \(|a_v^{-1}-1|\leq 2|a_v-1|\). The continuation uses the lemma to establish convergence of the reciprocal product.

A \emph{repair} exercise supplies a faulty proof and Lean's diagnostic. The solver returns a complete corrected proof, which may take a different route from the faulty one. We group repairs, continuations, hinted proofs, and bridges as \emph{process exercises}.

Of 1,742 proposed process exercises, 456 concern held-out theorems and 258 have unresolved parent mappings or dependencies. We replay the remaining 1,028 exercises on 677 training theorems. Lean accepts all reference solutions and reproduces the displayed goals for all 367 continuations and bridges.

\subsection{Sampling and Verifying New Solutions}

We withhold the reference solution and sample answers from DeepSeek V4.1 Flash, HY4 Flash, HY4 Standard, and MiMo V2.6 Pro. Each teacher receives the exercise as it will appear to the student. We use the highest configured reasoning setting for each teacher and retain responses with both a reasoning trace and a complete formal answer.

We reconstruct a proof of the parent theorem from each answer. For a continuation, we append the proposed suffix to the supplied prefix. For a bridge, we bind the proposed statement and proof as a local lemma. The continuation must close the goal using that lemma, a dependency we check in the proof term produced by Lean. In the reciprocal argument, the term proving convergence of the second product contains a reference to the new summability lemma.

Lean checks each completed proof against the closed type saved at extraction. In Equation~\ref{eq:running}, for instance, the exponent ranges over all integers, so a proof restricted to natural exponents would fail. We inspect transitive axiom dependencies, allowing propositional extensionality, classical choice, and quotient soundness. After deduplication we keep distinct solutions with the reasoning that produced them.

\subsection{Coverage and Diversity}

\begin{table}[t]
\centering
\caption{Composition of Riemann-8K. The two formats share 411 parent theorems. Token shares use the supervised tokens in one Qwen epoch. Table~\ref{tab:exercise-formats} reports individual exercise types.}
\label{tab:core}
\small\setlength{\tabcolsep}{1.2pt}
\begin{tabular*}{\columnwidth}{@{\extracolsep{\fill}}lrrrr@{}}
\toprule
Format & Parents & Exercises & Demonstrations & Token share\\
\midrule
\TrainingRows
\bottomrule
\end{tabular*}
\end{table}

\begin{table*}[t]
\centering
\caption{Proof success before and after fine-tuning on Riemann-8K. Each entry gives \pa{1} / \pa{4} (\%). Avg.\ (4) weights the four benchmarks equally. Numbers below benchmark names give test set sizes.}
\label{tab:main}
\small\setlength{\tabcolsep}{3pt}
\begin{tabular*}{\textwidth}{@{\extracolsep{\fill}}llrrrrr@{}}
\toprule
Model & Checkpoint & miniF2F & ProofNet & ProverBench & FATE-M & Avg.\ (4)\\
 & & (244) & (186) & (312) & (148) & \\
\midrule
\MainRows
\bottomrule
\end{tabular*}
\end{table*}

Process exercises expand the set of parent theorems available for training. Of the 677 theorems with proposed process exercises, whole proofs alone cover 432 (63.81\%). Adding process exercises raises coverage to 595 (87.89\%). The 163 additional theorems include the infinite-product example, for which we retain three demonstrations.

For 411 theorems, we retain both formats (Table~\ref{tab:core}). In a whole proof of the integer-power bound, the teacher derives \(u\ne0\) as part of the answer. In the continuation, that fact is available as a premise for the argument about negative powers.

The 1,882 process demonstrations contribute 25.40\% of the supervised tokens. Under Qwen's tokenizer the median continuation has 9,876 supervised tokens, compared with 14,975 for a whole proof. A bridge requires a choice of lemma, its proof, and a continuation. The median bridge response spans 28,452 tokens, nearly twice the median for a whole proof.

Different teachers provide alternative proofs as well as solutions to different problems. Of the 2,561 exercises with multiple demonstrations, 2,539 have answers from at least two teachers. DeepSeek V4.1 Flash and HY4 Flash together cover 4,436 exercises. All answers to the remaining 346 come from HY4 Standard and MiMo V2.6 Pro, extending coverage by 282 parent theorems (Table~\ref{tab:teacher-coverage}).

The source directory of each theorem identifies its mathematical family. Riemann-8K spans 70 such families. Abelian variety theory contributes 3,658 demonstrations. The other 4,400 cover subjects ranging from automorphic arithmetic and period integrals to the Weil bound and reductive groups.

\section{Experimental Setup}
\label{sec:setup}

\subsection{Fine-Tuning Open-Weight Provers}

We fine-tune each model's language parameters on all 8,058 demonstrations in its native reasoning format. The supervised loss covers the teacher's reasoning and formal answer. Prompt tokens, including any supplied proof prefix, are masked.

Because the Lean proof follows the reasoning trace, truncating a long response can cut off the proof. With Qwen's tokenizer and chat template, half of the examples fit in 17,075 tokens and 95\% fit in 57,865. The longest spans 127,726 tokens. The 1,620 examples longer than 32,768 tokens account for 45.5\% of all tokens.

We pack complete conversations into blocks, with attention confined to each conversation. Qwen uses blocks of 131,072 tokens. A full pass over Riemann-8K with Qwen comprises 177.31 million tokens, including 160.76 million supervised tokens.

Each full epoch covers every demonstration once. The size and source studies start from the original Qwen weights. In the size study, we train for two full epochs on each nested subset. Table~\ref{tab:configs} lists the training configurations.

\subsection{Benchmarks and Proof Verification}

The main evaluation covers 890 theorems across four public benchmarks. We use 244 olympiad problems from miniF2F \citep{zheng2022minif2f}, 186 undergraduate textbook problems from ProofNet \citep{azerbayev2023proofnet}, 312 competition and textbook problems from DeepSeek-ProverBench \citep{ren2025proverbench}, and 148 abstract algebra exercises from FATE-M \citep{shen2025real}.

Each prompt supplies a theorem statement and its local Lean context. We allow four attempts per theorem, each with a budget of 32,768 output tokens for reasoning and formal code. Lean has 120 seconds to check each candidate. Attempts that end during reasoning count toward the budget and receive no credit.

We use each model's native chat template and fix its decoding policy across checkpoints. Qwen uses temperature 0.8 and top-\(p\) 0.95. We pair its outputs by theorem, prompt, seed, and draw index. This lets us distinguish changes in submission from changes in acceptance (Section~\ref{sec:submission}). The five reference models in Table~\ref{tab:models} receive the same number of attempts and the same output budget.

\begin{figure*}[t]
\centering\includegraphics[width=\textwidth]{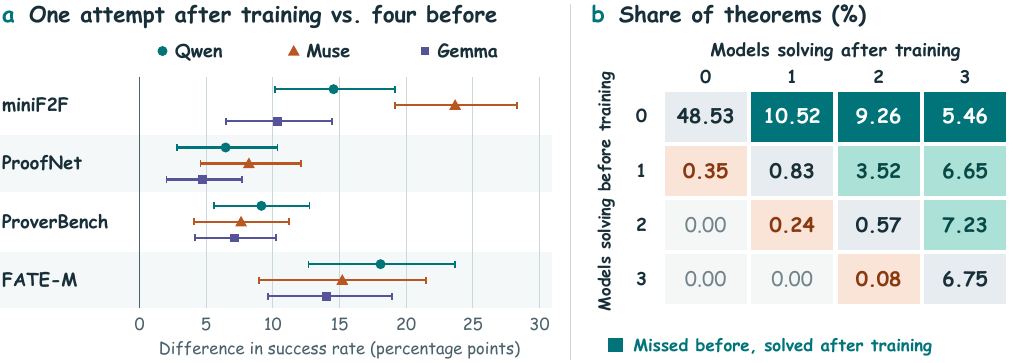}
\caption{Proof success across four benchmarks. \textbf{a} Fine-tuned \pa{1} minus original \pa{4} with paired error bars (Section~\ref{sec:metrics}). \textbf{b} Mean share of theorems solved by each number of models before and after training. The highlighted cells show theorems that all three models missed before training and at least one solved afterward.}
\label{fig:transfer}
\end{figure*}

\begin{table*}[t]
\centering
\caption{Four attempts per problem with up to 32,768 output tokens per attempt. Entries give \pa{1} / \pa{4} (\%). Parentheses indicate the reasoning effort requested from each API.}
\label{tab:models}
\small\setlength{\tabcolsep}{3pt}
\begin{tabular*}{\textwidth}{@{\extracolsep{\fill}}lrrrrr@{}}
\toprule
Model & miniF2F & ProofNet & ProverBench & FATE-M & Avg.\ (4)\\
\midrule
\ModelComparisonRows
\bottomrule
\end{tabular*}
\end{table*}

\subsection{Measuring Proof Success}
\label{sec:metrics}

We measure both the probability of success on one attempt and the fraction of problems solved within four attempts. For a benchmark with \(N\) theorems, let \(s_j\) be the number of attempts that Lean accepts for theorem \(j\). Our estimates are
\begin{equation}
  \pa{1}=\frac{\sum_j s_j}{4N},\qquad
  \pa{4}=\frac{\sum_j\mathbf{1}[s_j>0]}{N}.
  \label{eq:metrics}
\end{equation}
We compute both rates within each benchmark from the same four draws. Avg.\ (\(B\)) gives the arithmetic mean across \(B\) benchmarks, with equal weight for each. All averages and differences use unrounded rates.

For the error bars in Figures~\ref{fig:transfer} and~\ref{fig:scaling}, we draw 10,000 bootstrap samples of theorems within each benchmark. A sampled theorem contributes all four attempts from every model under comparison. The bars span the central 95\% of the resulting estimates.

\section{Main Results}
\label{sec:transfer}

Training on Riemann-8K more than doubles both mean \pa{1} and mean \pa{4} for all three models (Table~\ref{tab:main}). This improvement extends to undergraduate mathematics. Qwen's four-attempt coverage of the textbook problems in ProofNet increases from 8.60\% to 22.04\%.

\subsection{One Attempt After Training Versus Four Before}

A prover can sample several candidate proofs at inference time and use Lean to select the first valid one. This makes four attempts by the original model a useful benchmark for a single attempt after training. The fine-tuned model has the higher success rate in all twelve comparisons in Figure~\ref{fig:transfer}a.

For the original Qwen model on miniF2F, increasing the sampling budget from one attempt to four raises coverage from 29.20\% to 39.34\%. After fine-tuning, Qwen solves 53.89\% of the problems in a single attempt on average. This gives it a margin of 14.55 percentage points over the original model with four attempts.

On FATE-M the advantage is larger. Qwen's success rate increases from 16.22\% in four attempts before training to 34.29\% in one afterward. With four draws the trained model solves just over half of FATE-M.

The margins range from 4.70 percentage points for Gemma on ProofNet to 23.67 for Muse on miniF2F. Each margin bounds the share of newly solved problems from below, since a previously solved theorem contributes at most zero to the difference.

\begin{figure*}[t]
\centering\includegraphics[width=\textwidth]{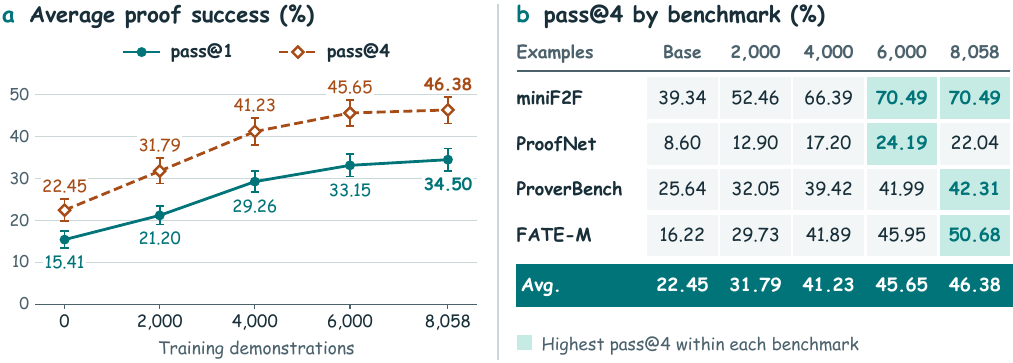}
\caption{Effect of training set size on Qwen. \textbf{a} Each point gives the mean over four equally weighted benchmarks. The original weights correspond to zero demonstrations. \textbf{b} Four-attempt coverage by benchmark. Shading marks the highest score in each row, including ties. Table~\ref{tab:transitions} reports the corresponding single-attempt results.}
\label{fig:scaling}
\end{figure*}

\begin{table*}[t]
\centering
\caption{Qwen fine-tuned on three proof corpora. Each run uses the solutions distributed with its corpus. Parentheses give the number of training demonstrations. Entries give \pa{1} / \pa{4} (\%) and their four-benchmark means.}
\label{tab:corpora}
\small\setlength{\tabcolsep}{3pt}
\begin{tabular*}{\textwidth}{@{\extracolsep{\fill}}lrrrrr@{}}
\toprule
Training corpus & miniF2F & ProofNet & ProverBench & FATE-M & Avg.\ (4)\\
\midrule
\CorpusComparisonRows
\bottomrule
\end{tabular*}
\end{table*}

\subsection{Gains from Newly Solved Theorems}

Newly solved theorems contribute \emph{76.9\% of the gain in mean \pa{1} for Qwen, 79.7\% for Muse, and 84.0\% for Gemma}. We classify a theorem as newly solved if all four attempts fail before training and at least one succeeds afterward. Depending on the model, these theorems make up 19.23\% to 27.12\% of a benchmark on average.

Within a benchmark, their contribution to \pa{1} is the number of accepted proofs on such theorems divided by all \(4N\) attempts. For Qwen, this accounts for 14.68 of the 19.09 percentage points gained on average.

Qwen often succeeds on several attempts at a newly solved problem. It finds a verified proof at least twice for 54 of the 77 such problems on miniF2F. All four attempts succeed on 15 of them. On ProofNet at least two attempts succeed for 20 of the 26 newly solved problems.

The overlap between models grows with coverage. After training, \emph{all three} solve 26.09\% of a benchmark on average. This nearly matches the 26.22\% solved by \emph{at least one} original model. The share solved by at least one fine-tuned model grows to 51.12\%. Figure~\ref{fig:transfer}b highlights the gains on problems missed by all three original models.

The gains extend across mathematical subjects. Qwen improves in \pa{1} across all ten categories of DeepSeek-ProverBench and in \pa{4} across nine (Table~\ref{tab:proverbench-groups}). Calculus and linear algebra together contribute 134 of the 312 problems. On the other 178 problems, drawn from eight categories including number theory and real analysis, \pa{4} increases from 23.03\% to 41.01\%.

\subsection{Comparison with Specialist and API Models}

Qwen trained on Riemann-8K outperforms both Goedel-Prover-V2-32B \citep{lin2025goedelv2} and OProver-32B \citep{ma2026oprover} on each benchmark at both sampling budgets (Table~\ref{tab:models}). Its mean \pa{1} of 34.50\% exceeds the stronger specialist's mean \pa{4} of 33.86\%. The largest gap between Qwen and Goedel-Prover-V2 is on FATE-M, where the difference in \pa{4} exceeds 20 percentage points.

HY4 Flash and DeepSeek V4.1 Flash supplied 85\% of the training demonstrations. On miniF2F, Qwen's \pa{4} of 70.49\% lies between their scores of 72.95\% and 65.98\%. We compare the problems Qwen solves in four attempts with the union of those solved by the two teachers in four attempts each.

Qwen solves seven miniF2F problems that neither teacher solves in those draws, along with five such problems on ProverBench and three on FATE-M. Averaged over the four benchmarks, 1.62\% of problems have a verified solution from Qwen and none from either teacher.

\section{Training Data and Prover Behavior}
\label{sec:scaling}

Qwen achieves the highest mean \pa{1} and \pa{4} of the three fine-tuned models. We use its checkpoints to study how performance varies with the size and source of the training set, then examine individual proof attempts on miniF2F and ProofNet.

\subsection{Scaling to 8,058 Demonstrations}

We shuffle Riemann-8K once and take the first 2,000, 4,000, 6,000, or all 8,058 demonstrations. Each run starts from the original Qwen weights. Sampling demonstrations in this order adds both new exercises and new solutions to exercises already present in a smaller subset.

With 2,000 demonstrations, Qwen's \pa{2} exceeds the original model's \pa{4} on every benchmark, averaging 26.92\% versus 22.45\%. For each problem, we average success over all six pairs of the four recorded attempts \citep{chen2021code}.

At all three larger training sizes, starting with 4,000 demonstrations, Qwen's \pa{1} exceeds the original model's \pa{4} on every benchmark (Table~\ref{tab:transitions}).

Both four-benchmark means rise at each increase in training set size (Figure~\ref{fig:scaling}). From 2,000 to 8,058 demonstrations, mean \pa{1} rises from 21.20\% to 34.50\% and mean \pa{4} from 31.79\% to 46.38\%. For a stricter measure of consistency, we count problems solved on \emph{all four} attempts. Their mean share nearly doubles, from 11.03\% to 21.64\%.

\subsection{Comparing Training Corpora}
\label{sec:corpora}

Of the three corpora in Table~\ref{tab:corpora}, Riemann-8K has the fewest demonstrations and gives Qwen the highest \pa{1} and \pa{4} on every benchmark. We compare its 8,058 demonstrations with all 35,112 multiturn trajectories from Agentic-Prover \citep{zhu2026davinci} and a random sample of 100,000 from Nemotron-Math-Proofs-v1 \citep{nvidia2025nemotron}, split nearly evenly between proof generation and repair. Each run starts from the original Qwen weights and uses the solutions released with its corpus.

The largest difference is on FATE-M. With Riemann-8K, Qwen reaches 50.68\% in four attempts. Its single-attempt rate of 34.29\% already exceeds four-attempt coverage with Agentic-Prover (28.38\%) or Nemotron (27.70\%).

\subsection{Adding Riemann-8K to an Open Proof Corpus}
\label{sec:problem-source}

Table~\ref{tab:corpora} compares corpora that differ in both problems and solutions. To study what Riemann-8K adds to an existing corpus, we hold the teacher fixed. We use DeepSeek V4.1 Flash to generate a verified proof for each of 1,000 Nemotron statements, then add 1,000 Riemann-8K demonstrations from the same teacher. We train Qwen for two epochs on each set and on their union (Table~\ref{tab:sources}).

Like miniF2F and ProofNet, the Nemotron subset asks for the entire body of a Lean declaration. The median user prompt spans 227 characters in Nemotron, 201 in miniF2F and 250 in ProofNet. The Riemann-8K subset combines 794 whole proofs with 206 process demonstrations. Its prompts often include local declarations or partial proofs and have a median length of 3,214 characters. Nemotron's closer match in format and length may help explain its higher scores at 1,000 examples.

\begin{table}[!ht]
\centering
\caption{Adding Riemann-8K demonstrations to an existing set. All solutions come from DeepSeek V4.1 Flash. Entries give \pa{1} / \pa{4} (\%) and the two-benchmark means.}
\label{tab:sources}
\renewcommand{\arraystretch}{1.38}
\footnotesize\setlength{\tabcolsep}{1.7pt}
\begin{tabular*}{\columnwidth}{@{\extracolsep{\fill}}lrrrr@{}}
\toprule
Source & \(n\) & miniF2F & ProofNet & Avg.\ (2)\\
\midrule
\SourceRows
\bottomrule
\end{tabular*}
\end{table}

Combining the two sources gives the highest scores on both benchmarks. Mean \pa{1} rises from 27.20\% to 30.39\% and mean \pa{4} from 38.28\% to 42.75\%. On ProofNet, Qwen retains all 25 theorems solved with the initial set and solves nine more.

\subsection{Mining Other Large Formalizations}
\label{sec:other-libraries}

We apply the method of Section~\ref{sec:construction} to two more Lean projects. The library for Fermat's Last Theorem (FLT) includes results on elliptic curves and modular forms~\citep{anthropic2026flt}. The Classification of Finite Simple Groups (CFSG) library covers topics in group theory and representation theory~\citep{cureton2026cfsg}.

For each theorem we preserve the local context and withhold all or part of the proof. A teacher supplies the missing argument, and Lean checks the reconstructed proof against the original statement. For FLT and CFSG, we retain one demonstration per parent theorem and match the mix of exercise types. Each corpus contains 2,299 whole proofs and 701 process demonstrations.

\newcommand{\FormalizationRows}{%
miniF2F & 46.00 / 63.11 & 47.75 / 61.89 & 53.89 / 70.49 & \textbf{54.41 / 72.13} \\
ProofNet & 10.22 / 19.89 & 10.08 / 18.28 & 15.05 / 22.04 & \textbf{15.73 / 24.73} \\
ProverBench & 29.49 / 40.06 & 26.60 / 35.26 & 34.78 / 42.31 & \textbf{36.06 / 43.91} \\
FATE-M & 27.87 / 43.24 & 32.09 / 51.35 & 34.29 / 50.68 & \textbf{41.22 / 58.11} \\
\midrule
Avg.\ (4) & 28.39 / 41.58 & 29.13 / 41.69 & 34.50 / 46.38 & \textbf{36.85 / 49.72} \\%
}

\begin{table}[!ht]
\centering
\caption{Qwen trained on each of the three corpora separately and on their union (14K). Each entry gives \mbox{\pa{1} / \pa{4}} (\%). Avg.\ (4) weights the four benchmarks equally.}
\label{tab:formalizations}
\renewcommand{\arraystretch}{1.62}
\footnotesize\setlength{\tabcolsep}{3pt}
\resizebox{\columnwidth}{!}{%
\begin{tabular}{@{}lrrrr@{}}
\toprule
Benchmark & FLT-3K & CFSG-3K & Riemann-8K & Joint (14K)\\
\midrule
\FormalizationRows
\bottomrule
\end{tabular}}
\end{table}

With either 3K corpus alone, Qwen's \pa{1} exceeds the original model's \pa{4} on all four benchmarks (Tables~\ref{tab:main} and~\ref{tab:formalizations}). Expanding Riemann-8K to 14,058 demonstrations with both corpora raises mean \pa{1} from 34.50\% to 36.85\% and mean \pa{4} from 46.38\% to 49.72\%. Both metrics improve on every benchmark. FATE-M shows the largest gain in \pa{4}, from 50.68\% to 58.11\%.

\subsection{Proof Submission and Acceptance}\label{sec:submission}

To separate gains in proof submission from gains in acceptance, we pair Qwen's attempts by theorem and draw index before and after training on Riemann-8K. Any nonempty formal answer counts as a submission (Table~\ref{tab:paired}).

With the same 32,768-token budget, Qwen's submission rate on miniF2F rises from 42.8\% to 83.7\%. Pairs with one submission account for 180 of 241 net additional successes. The other 61 come from the 413 pairs with two submissions, where acceptance rises from 69.0\% to 83.8\%.

{\clubpenalty=10000 On ProofNet, submissions rise from 22.6\% to 75.9\%. In the 164 pairs with two submissions, accepted proofs rise from 40 to 78, contributing 38 of 72 net additional successes.\par}

After training, Qwen uses 37.9\% fewer tokens per attempt on miniF2F and 33.7\% fewer on ProofNet. If we stop at the first success or after four draws, savings per problem reach 49.9\% and 37.0\%, respectively (Table~\ref{tab:decoding}).

\subsection{Lean Names Shared by Reasoning and Proofs}
\label{sec:traces}

In Riemann-8K, reasoning precedes Lean code. We track how often a name Qwen mentions early in its reasoning reappears in its proof. We count a match if a qualified Lean name or one of eleven tactics occurs in both the first 256 words of reasoning and the proof. To exclude direct copying, we ignore names in the prompt (Appendix~\ref{sec:traceprotocol}).

More submissions create more opportunities for a match, so we compare draws on which both checkpoints submit. Among these pairs, the match rate changes from 68.3\% to 74.8\% on miniF2F and from 19.5\% to 18.3\% on ProofNet (Table~\ref{tab:reuse}).

Among paired submissions on ProofNet, 35 of 38 net gains come from the 120 pairs with no match at either checkpoint (Table~\ref{tab:match-gains}). Lean accepts 26 proofs in this group before training and 61 afterward. On miniF2F, pairs with no match account for 21 of 61 net gains and pairs with a match at both checkpoints for 26.

\section{Related Work}

\paragraph{Mining formal libraries.}
LeanDojo links tactic states in mathlib to available premises \citep{yang2023leandojo}. LEAN-GitHub draws proofs from a broader set of projects \citep{wu2024leangithub}. The local context tells us which facts are available, and the dependency graph records which ones a proof uses. Tracing dependencies from five concluding theorems in the Riemann hypothesis library, \citet{askianakis2026recombining} compares 58 proof steps with earlier arguments. We use local context to design exercises and trace dependencies in the compiled library to identify the parent theorems used in the final proof.

\paragraph{Synthesizing new problems.}
Informal problems provide a starting point for Lean Workbook and DeepSeek-Prover, which translate the statements into Lean \citep{ying2024workbook,xin2024synthetic}. A prover's own attempts can also guide the choice of problems. STP trains a conjecturer alongside a prover \citep{dong2025stp}, while Goedel-Prover-V2 turns goals left open by unsuccessful attempts into new training problems \citep{lin2025goedelv2}. In a research library, the same statement can support several exercises. Moving the end of the supplied proof prefix changes which facts the solver can use and which inferences it must make.

\paragraph{Discovering intermediate lemmas.}
In PACT, one task predicts the next lemma from the current tactic state \citep{han2022pact}. IsarStep withholds an intermediate proposition and supplies the surrounding steps of an Isabelle proof \citep{li2021isarstep}. DeepSeek-Prover-V2 generates intermediate statements by recursively decomposing theorems into subgoals \citep{ren2025proverbench}. For the decomposition and assembly tasks of daVinci-Prover, \citet{zhu2026davinci} give the teacher a verified proof to guide its choice of auxiliary results. Riemann-8K bridge exercises give the teacher the proof prefix and the open goal while withholding the remaining argument. The teacher chooses an intermediate statement, proves it, and supplies a continuation whose proof term depends on the new lemma.

\paragraph{Verifying demonstrations.}
In STaR, agreement with a known answer determines which reasoning traces enter the training set \citep{zelikman2022star}. A proof assistant can check the steps of an argument as well. Lean-STaR generates thoughts from known tactics and then trains on successful proofs sampled by the model \citep{lin2024leanstar}. DeepSeek-Prover-V1.5 uses feedback from Lean during reinforcement learning and proof search \citep{xin2024prover}. Riemann-8K uses the original declaration to check solutions that range from a few lines of a continuation to a complete proof. Reconstructing the declaration lets Lean check that the new steps fit the earlier ones and establish the original theorem.

\paragraph{Selecting training examples.}
LIMA studies the effect of carefully chosen demonstrations on instruction following \citep{zhou2023lima}. LIMO and s1 examine how problem difficulty, diversity, and solution quality affect reasoning \citep{ye2025limo,muennighoff2025s1}. OpenThoughts varies both problem sources and teacher models \citep{guha2025openthoughts}. In formal mathematics, two teachers can contribute different proofs of the same theorem or solve different theorems. We keep distinct verified proofs and measure how much each teacher adds to the set of exercises and parent theorems covered by the training data (Table~\ref{tab:teacher-coverage}).

\section{Conclusion}

Riemann-8K turns a formalization of the Riemann hypothesis into training data for open-weight provers. The gains extend from competition mathematics to abstract algebra. For all three models, previously missed problems account for over three quarters of the gain in mean \pa{1}. Leaving the choice of lemma open can elicit a new proof. In the infinite-product example, a teacher applies the library's convergence theorem to reciprocals, a step absent from the source proof. Adding 6,000 demonstrations mined from FLT and CFSG to Riemann-8K improves both metrics on all four benchmarks for Qwen.

\clearpage
\section*{Impact Statement}

Researchers and educators can use Riemann-8K to study alternative proofs of the same theorem. Lean verifies the formal proof, while the accompanying natural-language reasoning may contain errors. Keeping the proof and its mathematical context together lets readers check which claims the formal argument establishes.

\AddToHookNext{shipout/after}{\balance}
\begingroup
\setlength{\bibsep}{5pt plus 2pt minus 1pt}
\bibliography{references}
\bibliographystyle{icml2026}

\clearpage
\endgroup
\appendix
\counterwithin{table}{section}
\counterwithin{figure}{section}
\onecolumn
\vspace*{0pt}
{\noindent\huge\bfseries Appendix\par}
\nobreak
\newcommand{\ConfigurationRows}{%
Qwen3.8-27B & DeepSpeed ZeRO-3 & 2 & \(2\times 10^{-5}\) & 131,072 & 127,726 \\
Muse-Glimmer-30B & Megatron & 3 & \(2\times 10^{-5}\) & 131,072 & 123,880 \\
Gemma-4-26B-A4B-it & Megatron & 3 & \(2\times 10^{-5}\) & 139,264 & 135,608 \\%
}

\newcommand{\PairedOutcomeRows}{%
Missed in all four & 146 & 34 & 180 & 27 & 36 & 63 \\
Solved at least once & 34 & 27 & 61 & 7 & 2 & 9 \\
\midrule All theorems & 180 & 61 & 241 & 34 & 38 & 72 \\%
}

\newcommand{\NameReuseRows}{%
All attempts & 284/976 (29.1\%) & 508/976 (52.0\%) & 32/744 (4.3\%) & 85/744 (11.4\%) \\
Submitted proofs & 284/418 (67.9\%) & 508/817 (62.2\%) & 32/168 (19.0\%) & 85/565 (15.0\%) \\
Paired submissions & 282/413 (68.3\%) & 309/413 (74.8\%) & 32/164 (19.5\%) & 30/164 (18.3\%) \\%
}

\newcommand{\NameGainRows}{%
Neither & 66 & 31 & 52 & +21 & 120 & 26 & 61 & +35 \\
Original only & 38 & 23 & 29 & +6 & 14 & 3 & 3 & 0 \\
Fine-tuned only & 65 & 44 & 52 & +8 & 12 & 5 & 5 & 0 \\
Both & 244 & 187 & 213 & +26 & 18 & 6 & 9 & +3 \\
\midrule Total & 413 & 285 & 346 & +61 & 164 & 40 & 78 & +38 \\%
}

\section{Data Construction and Training Protocol}
\label{sec:protocol}

\paragraph{Source and splits.}
We replay the 5,905 selected modules at revision \texttt{7cbf7a0} with Lean 4.33.1 and mathlib \texttt{0df444a}. We allocate 10,637 of the 14,425 whole-proof candidates to training, 1,141 to validation, 1,324 to in-distribution testing, and 1,323 to testing on held-out families. All exercises for a parent theorem inherit its split.

\paragraph{Verification.}
Each response must include a nonempty reasoning trace and a formal answer in the requested format within the token budget. We reject proofs that change the target, use placeholders or introduce axioms. For bridge exercises, we also check that the proof term uses the proposed lemma.

\paragraph{Training split.}
After deduplication, 8,177 verified demonstrations remain. We reserve 119 from 64 parent theorems to monitor loss and train on 8,058 demonstrations from the other 4,139 parent theorems.

\begin{table}[!ht]
\centering
\caption{Training on Riemann-8K. Lengths are in tokens, measured with each model's native tokenizer and chat template.}
\label{tab:configs}
\small\setlength{\tabcolsep}{3pt}
\begin{tabular*}{\textwidth}{@{\extracolsep{\fill}}llrrrr@{}}
\toprule
Model & Framework & Full epochs & Peak learning rate & Block length & Longest example\\
\midrule
\ConfigurationRows
\bottomrule
\end{tabular*}
\end{table}

\paragraph{Optimization.}
We train each model in BF16 on eight 80\,GB H100 GPUs, with 3\% warm-up followed by cosine learning rate decay.

\paragraph{Nested subsets.}
We shuffle Riemann-8K once with seed 47. The first 2,000, 4,000, 6,000 and 8,058 demonstrations cover 1,785, 3,112, 4,094 and 4,782 distinct exercises, respectively.

\begin{table}[htbp]
\centering
\caption{Qwen trained on nested subsets of Riemann-8K. Entries give \pa{1} / \pa{4} (\%) and the four-benchmark means.}
\label{tab:transitions}
\small\setlength{\tabcolsep}{3.3pt}
\begin{tabular*}{\textwidth}{@{\extracolsep{\fill}}lrrrrr@{}}
\toprule
Examples & miniF2F & ProofNet & ProverBench & FATE-M & Avg.\ (4)\\
\midrule
\ScalingRows
\bottomrule
\end{tabular*}
\end{table}

\paragraph{Benchmark versions.}
We use miniF2F \texttt{5746b7d} and ProofNet \texttt{5da820b} for the main evaluation. Of 325 DeepSeek-ProverBench problems at \texttt{3b9f0670}, 312 elaborate with complete headers, including 97 with source premises. FATE-M contributes 148 of 150 exercises at \texttt{4eb33c8c}.

\clearpage
\section{Proof Generation and Decoding Costs}
\label{sec:receipts}

For each theorem and draw index, we pair the original Qwen model's attempt with the fine-tuned model's attempt. This gives 976 pairs on miniF2F and 744 on ProofNet.

\begin{table}[!ht]
\centering
\caption{Qwen before (Base) and after fine-tuning (SFT). \emph{At cap} gives the share of attempts that reach 32,768 tokens. \emph{Stop at success} gives the expected tokens per problem when generation stops at the first accepted proof or after four attempts.}
\label{tab:decoding}
\small\setlength{\tabcolsep}{3pt}
\begin{tabular*}{\textwidth}{@{\extracolsep{\fill}}llrrrrr@{}}
\toprule
& & \multicolumn{2}{c}{Proof success (\%)} & \multicolumn{3}{c}{Output cost}\\
\cmidrule(lr){3-4}\cmidrule(l){5-7}
Benchmark & Qwen & \pa{1} & \pa{4} & Tokens/try & At cap (\%) & Stop at success\\
\midrule
\SuccessCostRows
\bottomrule
\end{tabular*}
\end{table}

\paragraph{Decoding cost.}\label{sec:token-cost}
We average the tokens used before stopping over all orderings of the four recorded attempts. When \(s>0\) proofs pass, each accepted proof has probability \(1/s\) of being the first success. Each failed attempt has probability \(1/(s+1)\) of preceding that success. We weight output lengths by these probabilities and count all four attempts if none succeeds.

\paragraph{Proof submissions.}
On newly solved theorems (Figure~\ref{fig:coverage}), we examine the original model's response for each draw that succeeds after fine-tuning. The original model submitted a proof that Lean rejected on 34 of 180 such draws on miniF2F and 36 of 63 on ProofNet. On the remaining draws it submitted no proof (Table~\ref{tab:paired}).

\begin{center}
\captionsetup{type=table}
\caption{Net change in the number of proofs Lean accepts, grouped by the original model's result on each theorem and the number of checkpoints that submit a proof on each paired draw.}
\label{tab:paired}
\small\setlength{\tabcolsep}{2pt}
\begin{tabular*}{0.94\linewidth}{@{\extracolsep{\fill}}lrrrrrr@{}}
\toprule
&\multicolumn{3}{c}{miniF2F}&\multicolumn{3}{c}{ProofNet}\\
\cmidrule(lr){2-4}\cmidrule(lr){5-7}
Original result & One submits & Both submit & Net & One submits & Both submit & Net\\
\midrule
\PairedOutcomeRows
\bottomrule
\end{tabular*}
\end{center}
\begin{center}
\centering
\captionsetup{type=figure}
\includegraphics[width=0.65\linewidth]{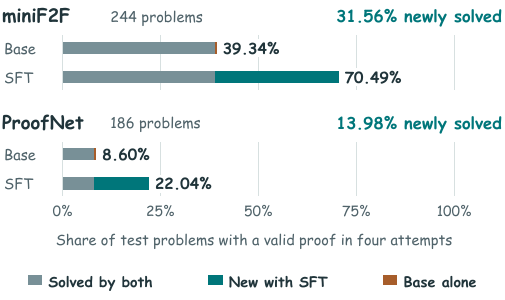}
\caption{Theorems solved within four attempts. Of the problems the original model missed, the fine-tuned model solves 77 on miniF2F and 26 on ProofNet.}
\label{fig:coverage}
\end{center}

\clearpage
\section{Lean Names in Reasoning and Proofs}
\label{sec:traceprotocol}

\paragraph{Name reuse.}
We take the text up to the end-of-thinking marker or the end of generation and split it on whitespace. A match occurs when a name absent from the prompt appears in both the first 256 words and the submitted proof. We track qualified names with a capitalized namespace and a final identifier starting in lowercase. We also track eleven tactics (\texttt{aesop}, \texttt{exact\_mod\_cast}, \texttt{field\_simp}, \texttt{interval\_cases}, \texttt{linarith}, \texttt{nlinarith}, \texttt{norm\_cast}, \texttt{norm\_num}, \texttt{push\_cast}, \texttt{ring\_nf} and \texttt{simp\_all}).

\begin{table}[!ht]
\centering
\caption{Counts and rates of name reuse. The last row compares the two checkpoints on the same draws by requiring a submitted proof from each.}
\label{tab:reuse}
\renewcommand{\arraystretch}{1.25}
\small\setlength{\tabcolsep}{3pt}
\begin{tabular*}{\textwidth}{@{\extracolsep{\fill}}lrrrr@{}}
\toprule
 & \multicolumn{2}{c}{miniF2F} & \multicolumn{2}{c}{ProofNet}\\
\cmidrule(lr){2-3}\cmidrule(lr){4-5}
Population & Original & Fine-tuned & Original & Fine-tuned\\
\midrule
\NameReuseRows
\bottomrule
\end{tabular*}
\end{table}

\begin{table}[!ht]
\centering
\caption{Proofs accepted by Lean among paired submissions. The first column identifies which checkpoints reuse a name from their own reasoning. Net is the change in accepted proofs after fine-tuning.}
\label{tab:match-gains}
\renewcommand{\arraystretch}{1.25}
\small\setlength{\tabcolsep}{3pt}
\begin{tabular*}{\textwidth}{@{\extracolsep{\fill}}lrrrrrrrr@{}}
\toprule
& \multicolumn{4}{c}{miniF2F} & \multicolumn{4}{c}{ProofNet}\\
\cmidrule(lr){2-5}\cmidrule(l){6-9}
Name reuse & Pairs & Original & Fine-tuned & Net & Pairs & Original & Fine-tuned & Net\\
\midrule
\NameGainRows
\bottomrule
\end{tabular*}
\end{table}

\section{Training Coverage and Transfer Across Subjects}
\label{sec:coverage-details}

\paragraph{From candidates to training exercises.}
The 4,782 exercises with a retained solution come from 4,139 parent theorems. Of these, 461 contribute more than one exercise.

\begin{table}[!ht]
\centering
\caption{Exercise formats in Riemann-8K. Indented rows subdivide process exercises. Token shares use the 160,764,715 supervised tokens in one Qwen epoch.}
\label{tab:exercise-formats}
\renewcommand{\arraystretch}{1.25}
\small\setlength{\tabcolsep}{4pt}
\begin{tabular*}{\textwidth}{@{\extracolsep{\fill}}lrrrrr@{}}
\toprule
Format & Candidates & Retained exercises & Demonstrations & Supervised tokens & Token share\\
\midrule
\FormatRows
\bottomrule
\end{tabular*}
\end{table}

\clearpage
\paragraph{Coverage by teacher.}
For each teacher or pair of teachers we count the distinct exercises and parent theorems they cover. Coverage is exclusive when the teacher or pair supplies every retained solution for that exercise or parent theorem.

\begin{table}[!ht]
\centering
\caption{Coverage by teacher and teacher pair. Token shares are fractions of the supervised tokens in one Qwen epoch.}
\label{tab:teacher-coverage}
\renewcommand{\arraystretch}{1.25}
\small\setlength{\tabcolsep}{3.5pt}
\begin{tabular*}{\textwidth}{@{\extracolsep{\fill}}lrrrrrr@{}}
\toprule
& \multicolumn{2}{c}{Training data} & \multicolumn{2}{c}{Exercises} & \multicolumn{2}{c}{Parent theorems}\\
\cmidrule(lr){2-3}\cmidrule(lr){4-5}\cmidrule(l){6-7}
Teacher & Demonstrations & Token share & Total & Exclusive & Total & Exclusive\\
\midrule
\TeacherRows
\bottomrule
\end{tabular*}
\end{table}

\begin{table}[!ht]
\centering
\caption{Qwen results by subject on DeepSeek-ProverBench. We use the subject in each problem identifier and weight problems equally. Scores are percentages and gains are in percentage points.}
\label{tab:proverbench-groups}
\renewcommand{\arraystretch}{1.25}
\small\setlength{\tabcolsep}{4pt}
\begin{tabular*}{\textwidth}{@{\extracolsep{\fill}}lrrrrrrr@{}}
\toprule
 & & \multicolumn{3}{c}{\pa{1}} & \multicolumn{3}{c}{\pa{4}}\\
\cmidrule(lr){3-5}\cmidrule(l){6-8}
Category & Problems & Original & Fine-tuned & Gain & Original & Fine-tuned & Gain\\
\midrule
\ProverBenchRows
\bottomrule
\end{tabular*}
\end{table}

\section{Limitations}
\label{sec:limitations}

Riemann-8K covers modules that can be replayed independently of the rest of the project. Extracting exercises from modules with internal imports would require loading the imported declarations in dependency order.

\end{document}